\documentclass[11pt]{article}
\usepackage[utf8]{inputenc}
\usepackage[T1]{fontenc}
\usepackage{lmodern}
\usepackage{microtype}
\usepackage[margin=1in]{geometry}
\usepackage{graphicx}
\usepackage{amsmath,amssymb,amsthm}
\usepackage{booktabs}
\usepackage{algorithm}
\usepackage{algpseudocode}
\usepackage[numbers,sort&compress]{natbib}
\usepackage{xcolor}
\usepackage[colorlinks=true,linkcolor=blue!50!black,citecolor=blue!50!black,urlcolor=blue!50!black]{hyperref}

\newtheorem{proposition}{Proposition}
\newtheorem{assumption}{Assumption}
\theoremstyle{remark}
\newtheorem{remark}{Remark}

\providecommand{\doi}[1]{doi:\href{https://doi.org/#1}{\nolinkurl{#1}}}
\newcommand{\Hs}{\mathcal{H}}
\newcommand{\A}{\mathcal{A}}
\newcommand{\E}{\mathbb{E}}

\title{Search, Then Race: A Simulation-Optimization Approach to Hyperparameter Tuning under Evaluation Noise}
\author{Mehdi Mashayekhi\thanks{Software and AI developer at ROSENXT Group. Corresponding author.}}
\date{}

\begin{document}
\maketitle

\begin{abstract}
The validation score that guides hyperparameter optimization (HPO) is noisy: it changes with the data split and the training seed, so the configuration with the best single score is often a lucky one. This paper treats HPO as simulation optimization and proposes SimOpt-HPO, a search-then-race procedure. SimOpt-HPO spends 80\% of the budget searching with the Tree-structured Parzen Estimator (TPE), mixed with occasional uniform draws, then races the three best configurations on fresh data splits and returns the one with the best pooled mean. The uniform draws make the returned configuration consistent on finite spaces as the budget grows. SimOpt-HPO is compared with random search, TPE, SMAC3 and BOHB at matched budgets on a held-out suite of 23 datasets (12 from OpenML-CC18, 8 from OpenML-CTR23, 3 multilabel), with support vector machines under nested cross-validation and multilayer perceptrons under repeated holdout. Over the 46 dataset--model problems SimOpt-HPO had the best average rank (2.39, TPE 2.72; Friedman $p=0.002$). It was better than BOHB by the Nemenyi test and, narrowly, by a Holm-corrected Wilcoxon test (adjusted $p=0.0497$), and it was indistinguishable from TPE (24 wins, 20 losses, mean difference $-0.0007$). The race changed the returned configuration in 57--73\% of tuning runs, and on the MLP problems SimOpt-HPO's reported score matched its test score on average, while the baselines over-reported by 0.005--0.009. Replicating a few finalists thus costs little and, on the MLP problems, removed the average optimism of the reported score, but at budgets of 50--60 evaluations it does not produce better models than TPE.
\end{abstract}


%==========================================================================
\section{Introduction}
\label{sec:intro}

Hyperparameters such as the learning rate, network width and depth, batch size, regularization strength, and kernel parameters determine much of the predictive performance of machine-learning models \citep{feurer2019hpo,bischl2023hpo}. Hyperparameter optimization (HPO) is therefore a routine but expensive step in model development. It is also a \emph{noisy} optimization problem. For a fixed configuration, the measured validation performance varies with the random train--validation split, the initialization, and the stochastic dynamics of training \citep{bouthillier2021variance,cawley2010overfitting}. An optimizer that compares configurations on single noisy evaluations, and returns the one with the highest observed score, selects partly on luck. The score it reports for that configuration is then optimistically biased, and the configuration itself may be worse than one it discarded \citep{cawley2010overfitting,varma2006bias}.

The dominant HPO tools are random search \citep{bergstra2012random}, sequential model-based optimization such as the Tree-structured Parzen Estimator (TPE) \citep{bergstra2011algorithms,bergstra2013hyperopt,akiba2019optuna,watanabe2023tpe}, random-forest-based SMAC \citep{hutter2011smac,lindauer2022smac3}, Gaussian-process methods \citep{snoek2012practical,frazier2018tutorial,garnett2023bayesian}, and multi-fidelity methods such as Hyperband, BOHB and DEHB \citep{li2018hyperband,falkner2018bohb,awad2021dehb}. They handle noise mostly implicitly: through a surrogate model's noise term, or, in SMAC, through an intensification routine that re-evaluates the incumbent.

\emph{Simulation optimization} (SO) treats the training pipeline as a stochastic simulator whose expected output is to be optimized, and re-evaluates promising solutions as a regular part of the procedure \citep{fu2002optimization,amaran2016simulation,ramamohan2024discrete}. SO methods come with asymptotic guarantees that depend on how effort is divided between exploring new solutions and re-estimating known ones \citep{andradottir2006overview,andradottir2009beese,hong2006compass}. Earlier work cast HPO for deep networks in this framework, with convergent procedures that mix global search, local search, incumbent refinement and search over a choice set of promising configurations, in fixed proportions set by the analyst \citep{mashayekhi2022ssrn,mashayekhi2022dissertation,mashayekhi2025arch}.

This paper proposes SimOpt-HPO, an SO method for HPO that separates search from selection. SimOpt-HPO uses the first 80\% of the budget to propose new configurations with TPE, mixed with a small share of uniform draws, and the last 20\% to race the three best configurations against each other on fresh data splits. It returns the configuration with the highest pooled mean. This is the classical racing idea of algorithm configuration \citep{maron1994hoeffding,birattari2002frace,lopezibanez2016irace}, applied once, at the end of a model-based search. Unlike the earlier SO procedures, which interleave replication with search in fixed proportions, SimOpt-HPO spends all of its replications on the few configurations that are candidates to be returned. The experiments test whether spending evaluations on replication pays off at budgets of 50--60 evaluations.

Section~\ref{sec:related} reviews related work. Sections~\ref{sec:problem}--\ref{sec:theory} formulate the problem, describe SimOpt-HPO and analyze it, and Sections~\ref{sec:setup}--\ref{sec:conclusion} report and discuss the experiments.

%==========================================================================
\section{Related work}
\label{sec:related}

\paragraph{Black-box and model-based HPO.}
Random search outperforms grid search when only a few hyperparameters matter \citep{bergstra2012random}, and it is one of the baselines in this study. Sequential model-based optimization fits a surrogate of the objective and chooses the next configuration by maximizing an acquisition function. TPE \citep{bergstra2011algorithms,bergstra2013hyperopt} models the densities of good and bad configurations and handles conditional, mixed spaces; its components were re-examined by \citet{watanabe2023tpe}, and it is the default sampler of Optuna \citep{akiba2019optuna}. It serves here both as a baseline and as the source of proposals in SimOpt-HPO. SMAC uses random-forest surrogates and, like SimOpt-HPO, spends evaluations on replication: its intensification procedure re-evaluates the incumbent on additional instances or seeds during the search \citep{hutter2011smac}, whereas SimOpt-HPO re-evaluates three finalists at the end. Its current implementation, SMAC3 \citep{lindauer2022smac3}, is also a baseline. Gaussian-process Bayesian optimization \citep{snoek2012practical,frazier2018tutorial,garnett2023bayesian} works well in low-dimensional continuous spaces. The analysis of the NeurIPS 2020 black-box optimization challenge, won by HEBO \citep{cowenrivers2022hebo}, which handles heteroscedastic and non-stationary objectives, confirmed that Bayesian optimization usually beats random search on ML tuning tasks \citep{turner2021bbo}. Later extensions mainly concern how configurations are proposed, for example with several local models \citep{eriksson2019turbo}, user priors \citep{hvarfner2022pibo,mallik2023priorband}, in-context learned surrogates \citep{muller2023pfns4bo,rakotoarison2024ifbo} or large language models \citep{zhang2023llmhpo,liu2024llambo}. For surveys see \citet{feurer2019hpo}, \citet{yang2020hpo}, \citet{bischl2023hpo} and, for the multi-objective case, \citet{karl2023mohpo}.

\paragraph{Multi-fidelity HPO.}
Multi-fidelity methods cut cost by evaluating many configurations cheaply and promoting only promising ones. Successive halving \citep{jamieson2016successive} and Hyperband \citep{li2018hyperband} allocate budgets by bandit-style elimination. BOHB replaces Hyperband's random sampling with a TPE-like model \citep{falkner2018bohb}, and DEHB uses differential evolution \citep{awad2021dehb}. When the fidelity is the number of repeated cross-validation replications, as for BOHB in this study, lowering it adds noise to the score but no bias. Multi-fidelity HPO is then closely related to budget allocation in SO \citep{chen2000ocba}.

\paragraph{Racing.}
Racing algorithms evaluate a set of candidates on a growing sequence of instances and discard candidates as soon as they are statistically dominated. Hoeffding races \citep{maron1994hoeffding} introduced the idea for model selection; F-race \citep{birattari2002frace} and iterated racing, implemented in irace \citep{lopezibanez2016irace}, made it a standard tool for configuring optimization algorithms. SimOpt-HPO uses a much simpler race, with a fixed set of three finalists, a fixed budget and no elimination, but for the same reason: to decide among a few candidates on more than one noisy observation each.

\paragraph{Noise, variance, and evaluation protocols.}
\citet{cawley2010overfitting} showed that over-fitting the model-selection criterion can produce selection bias comparable in size to the differences between learning algorithms. \citet{varma2006bias} showed that reporting the tuned cross-validation score is optimistically biased and that nested cross-validation removes this bias. \citet{bouthillier2021variance} quantified how data sampling, initialization and HPO randomness contribute to benchmark variance, and argued for randomizing these sources and reporting variability. For comparing several algorithms across datasets, \citet{demsar2006statistical} recommended the Friedman test \citep{friedman1937use}, preferably with the Iman--Davenport correction \citep{iman1980approximations}, followed by the Nemenyi post-hoc test \citep{nemenyi1963distribution}. \citet{benavoli2016posthoc} cautioned that mean-rank post-hoc tests depend on the set of algorithms compared, and recommended pairwise signed-rank tests \citep{wilcoxon1945individual} with family-wise correction \citep{holm1979simple}. Both are reported here, along with any disagreement between them.

\paragraph{Simulation optimization.}
SO optimizes a performance measure that can only be estimated by stochastic simulation \citep{fu2002optimization,amaran2016simulation}. Random-search SO methods are globally convergent when they sample every region infinitely often and re-estimate candidate solutions enough to drive estimation error to zero \citep{andradottir2006overview}. Examples are COMPASS \citep{hong2006compass} and the balanced explorative and exploitative search with estimation (BEESE) framework \citep{andradottir2009beese}. Ranking-and-selection and optimal computing budget allocation decide how many replications each candidate receives \citep{kim2006selecting,chen2000ocba}. Common random numbers, which evaluate competing systems on the same random inputs, are the classical variance-reduction device for comparing them \citep{glasserman1992crn,law2015simulation}. \citet{ramamohan2024discrete} applied discrete SO with ranking-and-selection to tuning ML hyperparameters. Earlier work by the author developed SO-based HPO for deep networks with four search actions and convergence guarantees \citep{mashayekhi2022ssrn,mashayekhi2022dissertation}, and design-of-experiments-based tuners for neural-network classifiers \citep{mashayekhi2025arch}.

\paragraph{Benchmarks.}
Standardized suites such as HPOBench \citep{eggensperger2021hpobench} and YAHPO Gym \citep{pfisterer2022yahpo} enable large-scale HPO comparisons with tabular and surrogate benchmarks. This study is about the noise in the evaluation itself, so it trains the models on real data instead of using tabulated or emulated scores. Its datasets are drawn from the curated OpenML benchmarking suites OpenML-CC18 for classification \citep{bischl2021cc18} and OpenML-CTR23 for regression \citep{fischer2023ctr23}, accessed through OpenML \citep{vanschoren2014openml,feurer2021openmlpython}.

%==========================================================================
\section{Problem formulation}
\label{sec:problem}

Let $\Hs$ be a mixed search space of continuous, integer and categorical hyperparameters. Let $D=\{(x_i,y_i)\}_{i=1}^n$ be the data available for tuning, that is, the training part of an outer split (Section~\ref{sec:protocol}). For a configuration $h\in\Hs$ and a random element $\xi$, let $S(h;\xi)\in[0,1]$ be the score of one inner evaluation. Here $\xi$ comprises the random partition of $D$ into $K$ folds and the seeds used for model initialization and stochastic training, and $S$ is the mean, over the $K\cdot r$ validation folds of $r$ repeated $K$-fold cross-validations, of a task metric $M$. Three metrics are used, all in $[0,1]$ with larger values better: balanced accuracy for classification, the coefficient of determination $R^2$ clipped below at 0 for regression, and the mean over labels of the per-label balanced accuracy for multilabel classification. The tuning objective is the expected score
\begin{equation}
\label{eq:objective}
\max_{h\in\Hs}\; \mu(h) = \E_\xi\big[S(h;\xi)\,\big|\,D\big].
\end{equation}
Each call to $S$ is a \emph{simulation replication}. Independent replications of the same $h$ use independent $\xi$, so their average is an unbiased estimator of $\mu(h)$. Note that $\mu$ is a conditional, cross-validation estimand defined on $D$. It is not the population generalization performance, which is estimated separately on untouched outer test data. The variance of $S(h;\xi)$ depends on $h$ and on the dataset, and it is not negligible compared with the differences between good configurations.

\paragraph{Selection bias.} Suppose a search evaluates $m$ configurations once each and returns the one with the highest observed score,
\[
\hat\jmath=\arg\max_{j\le m} S(h_j;\xi_j).
\]
Even if all $h_j$ had the same $\mu$, the expected observed score of the returned configuration, $\E[S(h_{\hat\jmath};\xi_{\hat\jmath})]$, would exceed $\mu$, by an amount that grows with $m$ and with the noise standard deviation. In practice the returned configuration is both over-rated and, when the noise is comparable to the true differences, often not the best of those evaluated. Replication reduces both effects. A fresh evaluation of $\hat h$ is independent of the event that selected it, so it is unbiased, and re-ranking a few finalists on several replications each makes the choice among them less dependent on luck.

%==========================================================================
\section{Methods}
\label{sec:method}

SimOpt-HPO keeps an archive $\A_t$ of evaluated configurations. For each $h\in\A_t$ the archive stores every fold-level score obtained so far and the pooled mean $\hat\mu_t(h)$. Configurations are identified by an exact key, so a re-evaluated configuration accumulates replications. Because every evaluation contributes the same number $K\cdot r$ of fold scores, $\hat\mu_t(h)$ is also the mean of the per-evaluation means. It returns $\arg\max_{h\in\A_T}\hat\mu_T(h)$ and reports $\hat\mu_T$ of that configuration.

\subsection{Search, then race}
\label{sec:race}

SimOpt-HPO has three parameters: the race fraction $\rho$, the number of finalists $k$, and the uniform-draw probability $q$. With budget $T$, it runs $T_s=\mathrm{round}((1-\rho)T)$ search steps followed by $T-T_s$ race steps (Algorithm~\ref{alg:race}).

\emph{Search phase.} At each search step, with probability $q$ a configuration is drawn from the base distribution $\pi$ of $\Hs$: uniform for linear-scale and integer parameters, log-uniform for log-scale parameters, uniform over categories. Otherwise a configuration is proposed by TPE through Optuna's ask-and-tell interface. The configuration is evaluated with fresh randomness, and its score is told to TPE. Uniform draws of new configurations are also added to TPE's history, so the model learns from every search evaluation. The uniform draws serve the theory: they keep positive probability on every configuration, whatever TPE does.

\emph{Race phase.} At each race step, the $k$ archive members with the highest pooled means are the finalists. Among them, the one with the fewest evaluations is re-evaluated, on a fresh partition with fresh training seeds; ties are broken in favour of the higher mean. The finalist set is recomputed at every step, so a configuration that falls out of the top $k$ after a poor replication is replaced by the next one.

The settings used throughout are $\rho=0.2$, $k=3$ and $q=0.1$. They were fixed before the held-out experiment and were not tuned on it. With $T=60$ the race has 12 steps and with $T=50$ it has 10, so each finalist receives three or four replications in addition to its first evaluation.

\begin{algorithm}[t]
\caption{SimOpt-HPO (one tuning run on data $D$ with budget $T$)}
\label{alg:race}
\begin{algorithmic}[1]
\Require search space $\Hs$, budget $T$, race fraction $\rho$, finalists $k$, uniform probability $q$
\State $\A\gets\emptyset$; $T_s\gets\mathrm{round}((1-\rho)T)$; initialize a TPE model
\For{$t=1,\dots,T$}
  \If{$t\le T_s$}
    \State with probability $q$: $h\sim$ base distribution of $\Hs$; otherwise $h\gets$ TPE.ask()
    \State evaluate $S(h;\xi_t)$ with fresh randomness $\xi_t$; add the fold scores to $\A[h]$
    \State TPE.tell$(h, S(h;\xi_t))$
  \Else
    \State $F\gets$ the $k$ members of $\A$ with the highest $\hat\mu(\cdot)$
    \State $h\gets$ the member of $F$ with the fewest evaluations (ties: higher $\hat\mu$)
    \State evaluate $S(h;\xi_t)$ with fresh randomness $\xi_t$; add the fold scores to $\A[h]$
  \EndIf
\EndFor
\State \Return $\hat h=\arg\max_{h\in\A}\hat\mu(h)$ and $\hat\mu(\hat h)$
\end{algorithmic}
\end{algorithm}

\subsection{Computational cost}
Each evaluation costs one $K\cdot r$-fold model-fitting run. SimOpt-HPO adds the cost of TPE, which is the same as for the TPE baseline, and the race adds only the sorting of the archive by pooled mean. Both are negligible next to model training at the dataset sizes used here.

%==========================================================================
\section{Theory}
\label{sec:theory}

Let $\mathcal{F}_t$ be the history generated by the first $t$ iterations, covering proposed configurations and observed scores.

\begin{assumption}
\label{ass:noise}
Scores are bounded, $S(h;\xi)\in[0,1]$. Conditional on $D$ and on the configuration evaluated, the randomness $\xi_t$ of each evaluation is drawn independently of $\mathcal{F}_{t-1}$ and of all other evaluations, with the same distribution for every evaluation of a given $h$.
\end{assumption}

The implementation satisfies this assumption up to the usual idealization of seeded pseudo-random numbers: every evaluation uses a newly seeded partition and newly seeded model training. All three task metrics lie in $[0,1]$ (Section~\ref{sec:problem}).

SimOpt-HPO is a fixed-budget procedure: its two phases are defined relative to $T$. Its natural asymptotic statement is therefore about runs with growing budget $T$ and fixed $\rho\in[0,1)$, $k\ge 1$ and $q\in(0,1]$, and about convergence in probability.

\begin{proposition}[consistency of SimOpt-HPO on finite spaces]
\label{prop:race}
Suppose $\Hs$ is finite, the base distribution satisfies $\pi(h)>0$ for every $h$, and Assumption~\ref{ass:noise} holds. Let $\hat h_T$ be the configuration returned by SimOpt-HPO with budget $T$. Then $P\big(\hat h_T\in\arg\max_h\mu(h)\big)\to 1$ as $T\to\infty$.
\end{proposition}

\begin{proof}
Represent the evaluation noise by independent ``stacks'': for each $h$, an i.i.d.\ sequence $Y_{h,1},Y_{h,2},\dots$ of evaluation scores with mean $\mu(h)$, where the $j$-th evaluation of $h$, whenever it happens, reads $Y_{h,j}$. Under Assumption~\ref{ass:noise} this representation gives the procedure the same joint law. The pooled mean of $h$ after $n$ evaluations is then $\bar Y_{h,n}=\frac1n\sum_{j\le n}Y_{h,j}$, whatever the order of the evaluations. By the strong law, $\sup_{n\ge n_0}|\bar Y_{h,n}-\mu(h)|\to 0$ almost surely as $n_0\to\infty$, for every $h$; so for any $\eta>0$ there is $n_0$ with $P\big(\exists h,\exists n\ge n_0: |\bar Y_{h,n}-\mu(h)|\ge\Delta/2\big)<\eta$, where $\Delta=\max_h\mu(h)-\max_{h\notin\arg\max\mu}\mu(h)>0$ is the gap between the best and the best suboptimal configuration (if every configuration is optimal there is nothing to prove). In the search phase the uniform draws are made with an independent coin, so the number of evaluations of $h$ is at least a $\mathrm{Binomial}(T_s,q\pi(h))$ variable, and $T_s\to\infty$. Hence $P(\min_h N_h(T)<n_0)\to 0$. On the complement of both events, every pooled mean is within $\Delta/2$ of its $\mu$, and the arg-max lies in $\arg\max\mu$. So $\limsup_T P(\hat h_T\notin\arg\max\mu)\le\eta$ for every $\eta>0$. The race phase only adds evaluations, so it does not affect the argument.
\end{proof}

\begin{remark}[what the race does at a finite budget]
\label{rem:race}
The consistency in Proposition~\ref{prop:race} comes from the uniform draws and would hold without a race ($\rho=0$). The race matters at a finite budget, where it acts on selection bias. A configuration that reaches the finalist set on the strength of a lucky first evaluation has a first score that is biased upward. Its race evaluations are fresh and independent of the event that made it a finalist, so they are unbiased, and after $n$ evaluations the bias of its pooled mean is diluted by the factor $1/n$. The final arg-max among $k=3$ finalists, each with several replications, still selects on noise, but among far fewer candidates and with much smaller noise. The race cannot recover from a search that never proposed a good configuration. It only improves the choice among, and the estimate of, the configurations the search has already found.
\end{remark}

\begin{remark}[continuous spaces]
\label{rem:continuous}
On continuous or mixed spaces with a positive base density, the uniform draws of SimOpt-HPO make the search dense: every set of positive measure is sampled infinitely often. Exact repeats of a newly sampled configuration occur, however, only through the race, so most configurations are judged on one evaluation, and denseness alone does not give consistency of the returned configuration. That requires extra structure, such as continuity of $\mu$ together with neighbourhood-based estimation as in BEESE \citep{andradottir2009beese}, a discretization of $\Hs$, or a growing replication schedule, as in the analysis of the earlier R-BEESE-C procedure \citep{mashayekhi2022ssrn,mashayekhi2022dissertation}.
\end{remark}

%==========================================================================
\section{Experimental setup}
\label{sec:setup}

\subsection{Datasets}
\label{sec:data}

The held-out suite has 23 datasets (Table~\ref{tab:datasets}). The 12 classification datasets come from OpenML-CC18 \citep{bischl2021cc18} and the 8 regression datasets from OpenML-CTR23 \citep{fischer2023ctr23}. They were chosen by a rule fixed before any held-out run: keep the datasets with at most 100 features and at most 50{,}000 instances; drop the 12 classification datasets used in an earlier evaluation of a development-stage variant; sort the remainder by number of instances; and take 12 (CC18) or 8 (CTR23) datasets at evenly spaced positions. The rule makes the suite span the size range of each benchmark without any choice by the author. The three multilabel datasets are the standard benchmarks yeast \citep{elisseeff2001yeast}, scene \citep{boutell2004scene} and emotions \citep{trohidis2008emotions}, taken from OpenML; they were not subject to the feature limit. No dataset of the held-out suite was used in designing SimOpt-HPO; that was done on the development suite of Section~\ref{sec:dev-setup}.

All data are retrieved from OpenML by dataset identifier with scikit-learn's loader. Categorical features are one-hot encoded and missing values are median-imputed. For computational tractability, datasets with more than 5{,}000 instances are reduced to a random subsample of 5{,}000 (seed 0, stratified for classification) before any splitting. Inputs, and for regression also the targets, are standardized inside each model pipeline, so the scaling is fit on training folds only.

One regression dataset, forest\_fires, turned out to be essentially unpredictable at this scale: every method scored $R^2=0$, the clipping floor, on every split, with the single exception of random search for the MLP (0.003). It contributes a tie to almost every comparison and is kept because the selection rule chose it.

\begin{table}[tbp]
\centering
\small\setlength{\tabcolsep}{4pt}
\caption{Held-out datasets. $n$ is the number of instances used (original count in parentheses where subsampled to 5{,}000); $d$ is the number of features after one-hot encoding. For classification, ``min.'' is the fraction of the smallest class.}
\label{tab:datasets}
\begin{tabular}{llrrl}
\toprule
Dataset & OpenML ID & $n$ & $d$ & Outputs \\
\midrule
\multicolumn{5}{l}{\emph{Classification (OpenML-CC18)}} \\
dresses-sales & 23381 & 500 & 167 & 2 classes (min.\ 0.42) \\
ilpd & 1480 & 583 & 12 & 2 classes (min.\ 0.29) \\
pima-diabetes & 37 & 768 & 8 & 2 classes (min.\ 0.35) \\
tic-tac-toe & 50 & 958 & 36 & 2 classes (min.\ 0.35) \\
MiceProtein & 40966 & 1{,}080 & 77 & 8 classes (min.\ 0.10) \\
car & 40975 & 1{,}728 & 27 & 4 classes (min.\ 0.04) \\
mfeat-zernike & 22 & 2{,}000 & 47 & 10 classes (min.\ 0.10) \\
splice & 46 & 3{,}190 & 347 & 3 classes (min.\ 0.24) \\
churn & 40701 & 5{,}000 & 37 & 2 classes (min.\ 0.14) \\
first-order-theorem & 1475 & 5{,}000 (6{,}118) & 51 & 6 classes (min.\ 0.08) \\
pendigits & 32 & 5{,}000 (10{,}992) & 16 & 10 classes (min.\ 0.10) \\
adult & 1590 & 5{,}000 (48{,}842) & 113 & 2 classes (min.\ 0.24) \\
\midrule
\multicolumn{5}{l}{\emph{Regression (OpenML-CTR23)}} \\
forest\_fires & 44962 & 517 & 31 & 1 target \\
QSAR\_fish\_toxicity & 44970 & 908 & 6 & 1 target \\
airfoil\_self\_noise & 44957 & 1{,}503 & 5 & 1 target \\
abalone & 44956 & 4{,}177 & 11 & 1 target \\
pumadyn32nh & 44981 & 5{,}000 (8{,}192) & 32 & 1 target \\
miami\_housing & 44983 & 5{,}000 (13{,}932) & 15 & 1 target \\
health\_insurance & 44993 & 5{,}000 (22{,}272) & 32 & 1 target \\
sarcos & 44976 & 5{,}000 (48{,}933) & 21 & 1 target \\
\midrule
\multicolumn{5}{l}{\emph{Multilabel}} \\
emotions & 40589 & 593 & 72 & 6 labels \\
scene & 40595 & 2{,}407 & 294 & 6 labels \\
yeast & 40597 & 2{,}417 & 103 & 14 labels \\
\bottomrule
\end{tabular}
\end{table}

\subsection{Models and search spaces}
\textbf{SVM.} Support vector machines \citep{cortes1995support} from scikit-learn \citep{pedregosa2011scikit}, backed by LIBSVM \citep{chang2011libsvm}: a support vector classifier, one per label for multilabel tasks, or support vector regression. The search space is $C\in[10^{-3},10^{2}]$ (log), $\gamma\in[10^{-4},1]$ (log) and kernel $\in\{\text{RBF},\text{polynomial},\text{sigmoid}\}$, plus, for regression, the tube width $\epsilon\in[10^{-3},1]$ (log, on the standardized target scale). Polynomial kernels with large $C$ and $\gamma$ can make LIBSVM's solver run almost indefinitely, so the solver is capped at $10^6$ iterations for all methods, and a non-converged fit is scored as is.

\textbf{MLP.} A multilayer perceptron trained with Adam \citep{kingma2015adam} for at most 150 epochs with early stopping on a 10\% internal validation split; it handles multilabel outputs natively. The six hyperparameters are the number of hidden layers $\in\{1,2,3\}$, units per layer $\in\{32,\dots,128\}$, initial learning rate $\in[10^{-4},10^{-1}]$ (log), batch size $\in\{16,\dots,128\}$, $L_2$ penalty $\alpha\in[10^{-6},10^{-2}]$ (log), and activation $\in\{\text{ReLU},\tanh\}$.

\subsection{Validation protocol}
\label{sec:protocol}
The SVM study uses \emph{nested cross-validation} with 5 outer folds. In each outer fold the optimizer sees only the outer training data and evaluates configurations by $r=2$ repeats of 3-fold inner cross-validation. The selected configuration is refit on the full outer training data and scored once on the untouched outer test fold. The MLP study uses \emph{repeated holdout}: 5 independent 80/20 outer splits, with the same inner protocol and the same refit-and-test procedure. Outer and inner splits are stratified for single-label classification and plain random splits otherwise. Within a dataset and model family, every method sees the same outer splits, so all comparisons are paired.

\subsection{Methods and budgets}
All methods receive the same budget of $T$ inner evaluations per outer split: $T=60$ for SVM and $T=50$ for MLP. Each evaluation is one $2\times 3$-fold cross-validation, or, for BOHB at its lower fidelity, one $1\times 3$-fold cross-validation.
\begin{itemize}
\item \textbf{SimOpt-HPO}: Algorithm~\ref{alg:race} with $\rho=0.2$, $k=3$, $q=0.1$, and Optuna's \texttt{TPESampler} with default settings.
\item \textbf{Random search} \citep{bergstra2012random}: $T$ independent draws from the base distribution.
\item \textbf{TPE}: Optuna's \texttt{TPESampler} \citep{akiba2019optuna,watanabe2023tpe} with default settings; it returns the configuration with the best observed score.
\item \textbf{SMAC3}: the hyperparameter-optimization facade of SMAC3 \citep{lindauer2022smac3}, a random-forest surrogate with intensification, with a non-deterministic objective and default settings.
\item \textbf{BOHB}: SMAC3's multi-fidelity facade, Hyperband scheduling with a model-based sampler \citep{falkner2018bohb}, with the number of inner cross-validation repeats as fidelity, $r\in\{1,2\}$.
\end{itemize}
The comparison contains SimOpt-HPO and these four baselines. DEHB \citep{awad2021dehb} is implemented in the harness, but it could not be installed in the locked software environment used for this study, so it is omitted. Experiments used Python 3.12, scikit-learn 1.9.1, Optuna 5.1.0, SMAC 2.4.1 and ConfigSpace 1.2.2 on an x86-64 workstation with a 6-core, 12-thread Intel Core i5-12600, with each (dataset, model) job in its own single-threaded process.

\subsection{Statistical analysis}
For each model family, the outer-test score is averaged over the five outer splits, which gives one number per dataset and method. The Friedman test \citep{friedman1937use} with the Iman--Davenport correction \citep{iman1980approximations} and the Nemenyi critical difference (CD) at $\alpha=0.05$ \citep{nemenyi1963distribution,demsar2006statistical} are applied to the five methods. Following \citet{benavoli2016posthoc}, SimOpt-HPO is also compared with each other method by a two-sided Wilcoxon signed-rank test \citep{wilcoxon1945individual} over datasets, with Holm's correction \citep{holm1979simple} across the four comparisons. Each model family is reported separately ($N=23$), and both are pooled ($N=46$ dataset--model problems). Ties are given average ranks, and zero differences are dropped from the Wilcoxon tests.

Three further measures describe the search itself. The \emph{optimism gap} is the reported inner score minus the outer-test score, averaged over splits and datasets. \emph{Search quality} is each method's average rank, across problems, by the best single inner evaluation it observed. \emph{Anytime rank} is the average rank, after each evaluation, of each method's reported incumbent score.

\subsection{Development suite}
\label{sec:dev-setup}
SimOpt-HPO was designed on a separate development suite of nine tasks available offline in scikit-learn \citep{pedregosa2011scikit}: breast cancer, digits and a noisy synthetic problem (classification); diabetes, Friedman~1 and Friedman~2 (regression); and three synthetic multilabel problems. These runs used SVMs, nested cross-validation with 5 outer folds, one repeat of 3-fold inner cross-validation, $T=40$, and three independent seeds. On this suite SimOpt-HPO was compared with other designs, among them an adaptive controller that mixes global, local and choice-set search with re-evaluation of the incumbent, extending the earlier fixed-proportion procedures \citep{mashayekhi2022ssrn,mashayekhi2022dissertation}, and a variant with TPE proposals and common random numbers. These runs guided design decisions and are not reported as evidence. The held-out jobs also ran three of these development-stage variants; they are available in version 0.1.0 of the released package but are not compared in this paper.

%==========================================================================
\section{Results}
\label{sec:results}

The held-out study comprised 46 tuning jobs, one per dataset and model family, each covering all five methods and all five outer splits, for 1{,}150 tuned models. Every job finished; no run failed. The whole study, including the development-stage variants run in the same jobs, took about 9.5 hours of wall-clock time with 11 concurrent processes.

\subsection{Main comparison}
\label{sec:main-results}

\begin{figure}[t]
\centering
\includegraphics[width=0.49\linewidth]{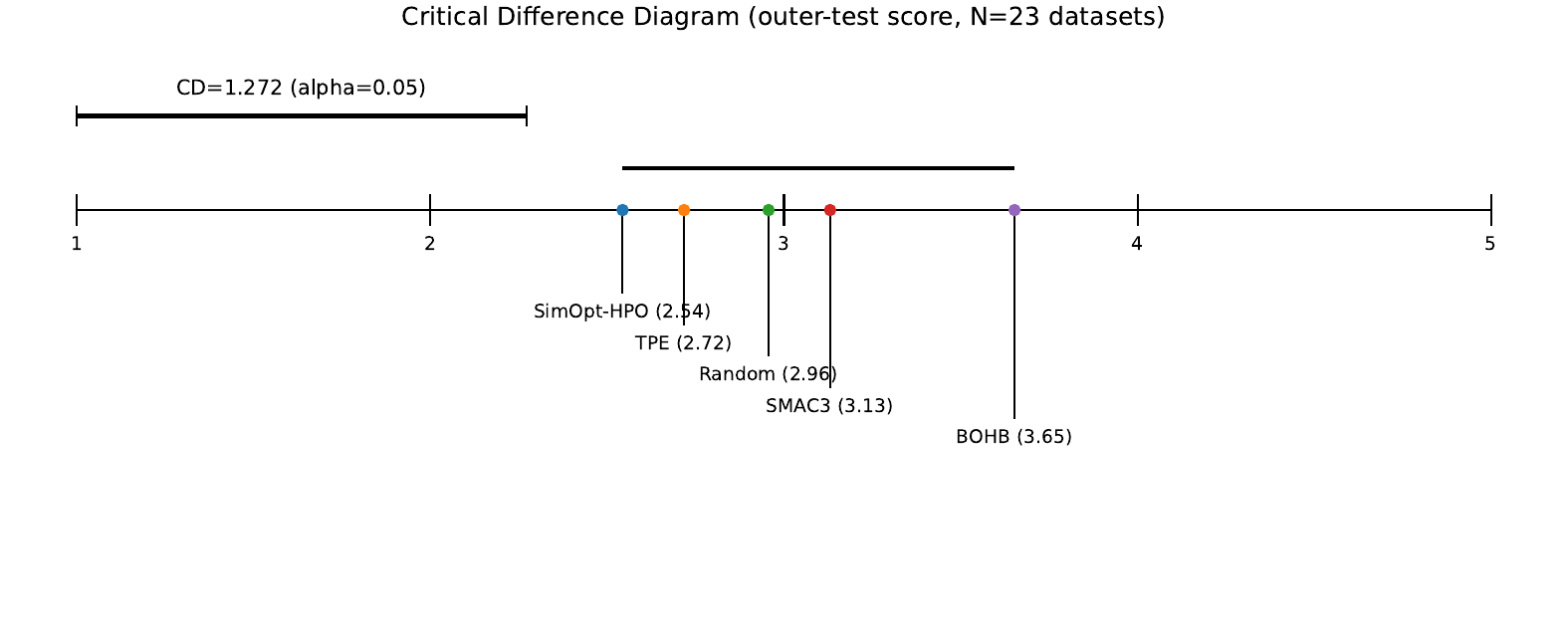}\hfill
\includegraphics[width=0.49\linewidth]{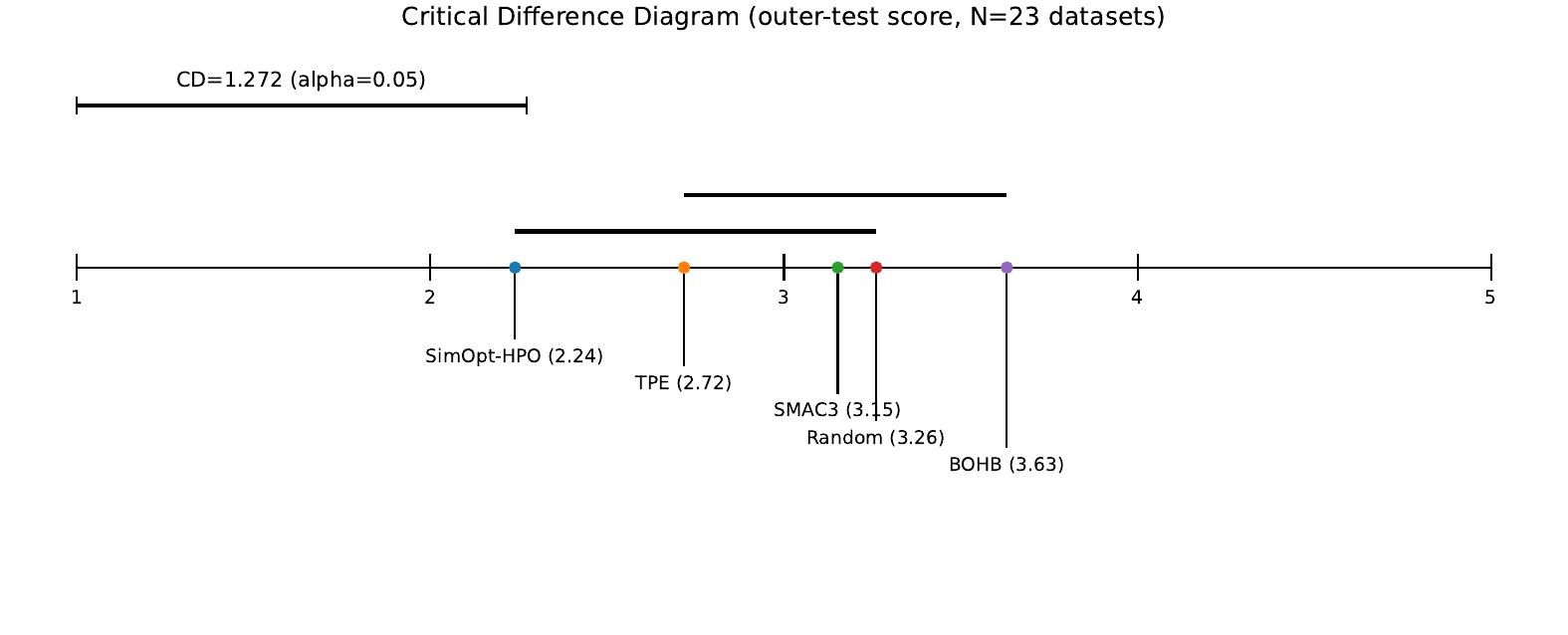}\\[2pt]
\includegraphics[width=0.49\linewidth]{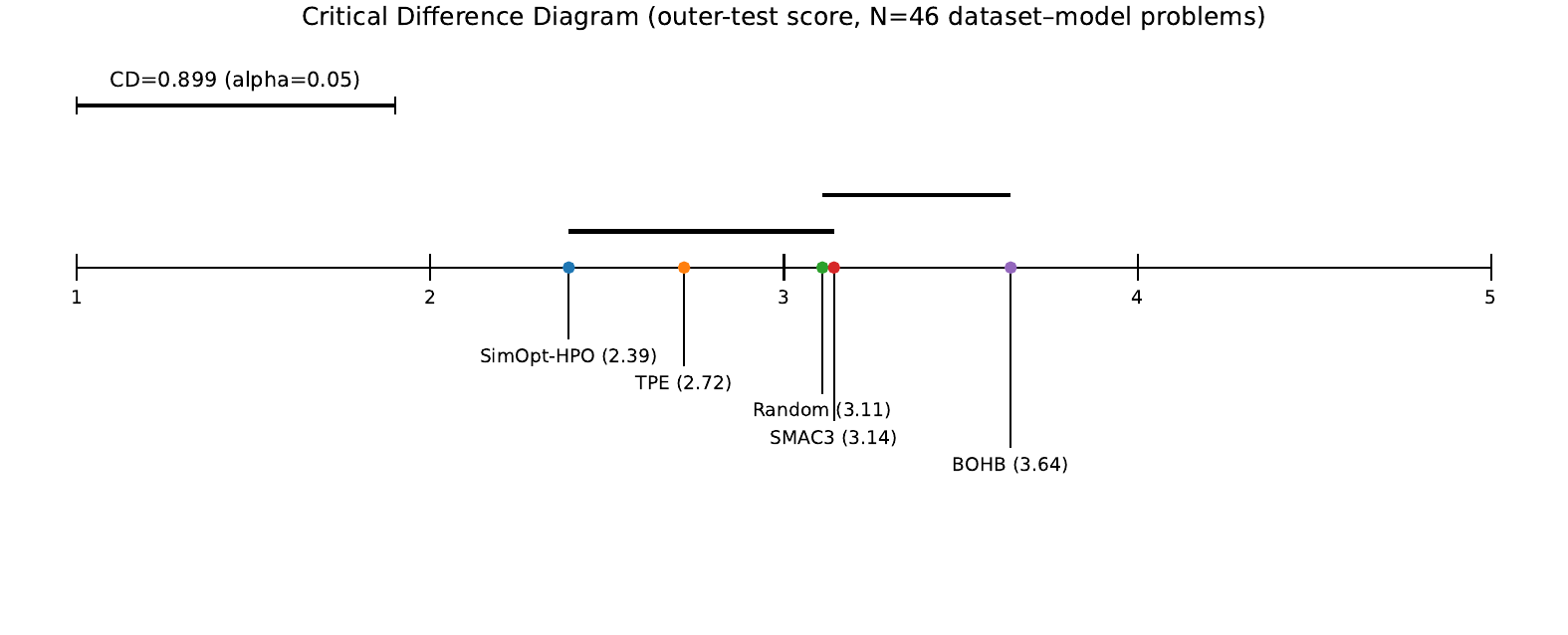}
\caption{Critical-difference diagrams of average ranks on the outer-test score (lower rank is better; Nemenyi, $\alpha=0.05$). Top left: SVM ($N=23$). Top right: MLP ($N=23$). Bottom: both families pooled ($N=46$). Methods joined by a bar are not significantly different.}
\label{fig:cd}
\end{figure}

Tables~\ref{tab:results-svm} and~\ref{tab:results-mlp} report the outer-test score of each method on each dataset, and Figure~\ref{fig:cd} shows the critical-difference diagrams. Absolute differences are small. Averaged over the 23 datasets, the five methods lie within 0.003 of each other for SVM (0.707--0.710) and within 0.006 for MLP (0.717--0.723), and these ranges are smaller than typical outer-split standard deviations.

\begin{table}[p]
\centering
\scriptsize
\setlength{\tabcolsep}{2.5pt}
\caption{SVM: outer-test score on the held-out suite (mean $\pm$ s.d. over 5 outer folds of nested CV). Best mean per dataset in bold. Average rank over all 23 datasets (1 = best).}
\label{tab:results-svm}
\begin{tabular}{lccccc}
\toprule
Dataset & SimOpt-HPO & Random & TPE & SMAC3 & BOHB \\
\midrule
\multicolumn{6}{l}{\emph{Classification (balanced accuracy)}} \\
MiceProtein & 0.993{\tiny$\pm$0.005} & \textbf{0.997}{\tiny$\pm$0.002} & 0.996{\tiny$\pm$0.002} & \textbf{0.997}{\tiny$\pm$0.004} & \textbf{0.997}{\tiny$\pm$0.004} \\
adult & 0.760{\tiny$\pm$0.012} & 0.758{\tiny$\pm$0.015} & 0.757{\tiny$\pm$0.017} & \textbf{0.763}{\tiny$\pm$0.013} & 0.758{\tiny$\pm$0.012} \\
car & 0.995{\tiny$\pm$0.008} & 0.991{\tiny$\pm$0.017} & \textbf{0.999}{\tiny$\pm$0.002} & 0.994{\tiny$\pm$0.007} & 0.991{\tiny$\pm$0.019} \\
churn & 0.821{\tiny$\pm$0.017} & 0.798{\tiny$\pm$0.030} & \textbf{0.828}{\tiny$\pm$0.018} & 0.806{\tiny$\pm$0.030} & 0.820{\tiny$\pm$0.019} \\
dresses-sales & 0.578{\tiny$\pm$0.067} & 0.577{\tiny$\pm$0.066} & \textbf{0.584}{\tiny$\pm$0.056} & 0.576{\tiny$\pm$0.057} & 0.552{\tiny$\pm$0.024} \\
first-order-theorem & 0.435{\tiny$\pm$0.020} & 0.430{\tiny$\pm$0.024} & 0.435{\tiny$\pm$0.017} & \textbf{0.437}{\tiny$\pm$0.016} & 0.428{\tiny$\pm$0.019} \\
ilpd & \textbf{0.650}{\tiny$\pm$0.030} & 0.612{\tiny$\pm$0.066} & 0.594{\tiny$\pm$0.017} & 0.591{\tiny$\pm$0.030} & 0.590{\tiny$\pm$0.020} \\
mfeat-zernike & 0.832{\tiny$\pm$0.026} & 0.837{\tiny$\pm$0.006} & 0.839{\tiny$\pm$0.004} & \textbf{0.840}{\tiny$\pm$0.011} & 0.839{\tiny$\pm$0.007} \\
pendigits & \textbf{0.995}{\tiny$\pm$0.002} & \textbf{0.995}{\tiny$\pm$0.002} & \textbf{0.995}{\tiny$\pm$0.003} & \textbf{0.995}{\tiny$\pm$0.003} & \textbf{0.995}{\tiny$\pm$0.003} \\
pima-diabetes & 0.726{\tiny$\pm$0.023} & \textbf{0.730}{\tiny$\pm$0.012} & 0.719{\tiny$\pm$0.023} & 0.714{\tiny$\pm$0.019} & 0.713{\tiny$\pm$0.024} \\
splice & 0.960{\tiny$\pm$0.006} & \textbf{0.962}{\tiny$\pm$0.003} & 0.960{\tiny$\pm$0.004} & 0.957{\tiny$\pm$0.005} & 0.959{\tiny$\pm$0.006} \\
tic-tac-toe & \textbf{0.987}{\tiny$\pm$0.012} & 0.986{\tiny$\pm$0.013} & 0.986{\tiny$\pm$0.014} & 0.986{\tiny$\pm$0.011} & \textbf{0.987}{\tiny$\pm$0.012} \\
\midrule
\multicolumn{6}{l}{\emph{Regression ($R^2$, clipped at 0)}} \\
QSAR\_fish\_toxicity & 0.610{\tiny$\pm$0.074} & \textbf{0.614}{\tiny$\pm$0.065} & 0.602{\tiny$\pm$0.086} & 0.601{\tiny$\pm$0.064} & 0.612{\tiny$\pm$0.071} \\
abalone & 0.551{\tiny$\pm$0.029} & 0.560{\tiny$\pm$0.015} & \textbf{0.567}{\tiny$\pm$0.019} & 0.560{\tiny$\pm$0.016} & 0.562{\tiny$\pm$0.022} \\
airfoil\_self\_noise & 0.821{\tiny$\pm$0.141} & 0.806{\tiny$\pm$0.064} & 0.855{\tiny$\pm$0.068} & 0.869{\tiny$\pm$0.033} & \textbf{0.888}{\tiny$\pm$0.018} \\
forest\_fires & \textbf{0.000}{\tiny$\pm$0.000} & \textbf{0.000}{\tiny$\pm$0.000} & \textbf{0.000}{\tiny$\pm$0.000} & \textbf{0.000}{\tiny$\pm$0.000} & \textbf{0.000}{\tiny$\pm$0.000} \\
health\_insurance & \textbf{0.386}{\tiny$\pm$0.039} & 0.372{\tiny$\pm$0.033} & 0.383{\tiny$\pm$0.042} & 0.374{\tiny$\pm$0.030} & 0.382{\tiny$\pm$0.033} \\
miami\_housing & 0.893{\tiny$\pm$0.020} & 0.890{\tiny$\pm$0.020} & \textbf{0.896}{\tiny$\pm$0.017} & \textbf{0.896}{\tiny$\pm$0.017} & 0.889{\tiny$\pm$0.026} \\
pumadyn32nh & 0.146{\tiny$\pm$0.066} & \textbf{0.160}{\tiny$\pm$0.030} & 0.159{\tiny$\pm$0.074} & 0.151{\tiny$\pm$0.050} & 0.149{\tiny$\pm$0.054} \\
sarcos & \textbf{0.967}{\tiny$\pm$0.012} & 0.966{\tiny$\pm$0.006} & 0.961{\tiny$\pm$0.024} & 0.963{\tiny$\pm$0.007} & 0.953{\tiny$\pm$0.011} \\
\midrule
\multicolumn{6}{l}{\emph{Multilabel (mean per-label balanced accuracy)}} \\
emotions & 0.764{\tiny$\pm$0.007} & 0.762{\tiny$\pm$0.006} & \textbf{0.767}{\tiny$\pm$0.013} & 0.763{\tiny$\pm$0.006} & 0.764{\tiny$\pm$0.016} \\
scene & 0.849{\tiny$\pm$0.018} & \textbf{0.858}{\tiny$\pm$0.014} & 0.843{\tiny$\pm$0.024} & 0.834{\tiny$\pm$0.025} & 0.830{\tiny$\pm$0.023} \\
yeast & \textbf{0.609}{\tiny$\pm$0.006} & 0.607{\tiny$\pm$0.008} & 0.605{\tiny$\pm$0.006} & 0.605{\tiny$\pm$0.010} & 0.601{\tiny$\pm$0.015} \\
\midrule
Average rank & 2.54 & 2.96 & 2.72 & 3.13 & 3.65 \\
Wins & 7 & 8 & 8 & 7 & 5 \\
\bottomrule
\end{tabular}
\end{table}

\begin{table}[p]
\centering
\scriptsize
\setlength{\tabcolsep}{2.5pt}
\caption{MLP: outer-test score on the held-out suite (mean $\pm$ s.d. over 5 repeated 80/20 holdouts). Best mean per dataset in bold. Average rank over all 23 datasets (1 = best).}
\label{tab:results-mlp}
\begin{tabular}{lccccc}
\toprule
Dataset & SimOpt-HPO & Random & TPE & SMAC3 & BOHB \\
\midrule
\multicolumn{6}{l}{\emph{Classification (balanced accuracy)}} \\
MiceProtein & \textbf{0.993}{\tiny$\pm$0.006} & 0.991{\tiny$\pm$0.008} & 0.988{\tiny$\pm$0.009} & 0.991{\tiny$\pm$0.010} & 0.984{\tiny$\pm$0.004} \\
adult & 0.752{\tiny$\pm$0.014} & 0.745{\tiny$\pm$0.023} & 0.745{\tiny$\pm$0.038} & \textbf{0.760}{\tiny$\pm$0.019} & 0.739{\tiny$\pm$0.023} \\
car & 0.985{\tiny$\pm$0.013} & \textbf{0.989}{\tiny$\pm$0.009} & 0.983{\tiny$\pm$0.016} & 0.980{\tiny$\pm$0.017} & 0.986{\tiny$\pm$0.011} \\
churn & 0.816{\tiny$\pm$0.021} & 0.841{\tiny$\pm$0.029} & 0.838{\tiny$\pm$0.017} & \textbf{0.842}{\tiny$\pm$0.035} & 0.836{\tiny$\pm$0.026} \\
dresses-sales & 0.502{\tiny$\pm$0.020} & 0.543{\tiny$\pm$0.043} & \textbf{0.557}{\tiny$\pm$0.029} & 0.526{\tiny$\pm$0.027} & 0.508{\tiny$\pm$0.054} \\
first-order-theorem & \textbf{0.401}{\tiny$\pm$0.020} & 0.396{\tiny$\pm$0.028} & 0.398{\tiny$\pm$0.031} & 0.361{\tiny$\pm$0.019} & 0.395{\tiny$\pm$0.027} \\
ilpd & \textbf{0.570}{\tiny$\pm$0.056} & 0.559{\tiny$\pm$0.049} & 0.569{\tiny$\pm$0.056} & 0.562{\tiny$\pm$0.045} & 0.521{\tiny$\pm$0.051} \\
mfeat-zernike & 0.823{\tiny$\pm$0.008} & 0.821{\tiny$\pm$0.011} & \textbf{0.830}{\tiny$\pm$0.017} & 0.822{\tiny$\pm$0.013} & 0.824{\tiny$\pm$0.009} \\
pendigits & \textbf{0.993}{\tiny$\pm$0.003} & 0.990{\tiny$\pm$0.002} & 0.990{\tiny$\pm$0.002} & \textbf{0.993}{\tiny$\pm$0.001} & 0.991{\tiny$\pm$0.002} \\
pima-diabetes & \textbf{0.725}{\tiny$\pm$0.030} & 0.677{\tiny$\pm$0.055} & 0.717{\tiny$\pm$0.013} & 0.724{\tiny$\pm$0.019} & 0.702{\tiny$\pm$0.037} \\
splice & 0.947{\tiny$\pm$0.005} & 0.947{\tiny$\pm$0.005} & \textbf{0.949}{\tiny$\pm$0.011} & 0.945{\tiny$\pm$0.010} & 0.947{\tiny$\pm$0.008} \\
tic-tac-toe & \textbf{0.973}{\tiny$\pm$0.014} & \textbf{0.973}{\tiny$\pm$0.013} & 0.966{\tiny$\pm$0.022} & 0.968{\tiny$\pm$0.021} & 0.968{\tiny$\pm$0.019} \\
\midrule
\multicolumn{6}{l}{\emph{Regression ($R^2$, clipped at 0)}} \\
QSAR\_fish\_toxicity & \textbf{0.604}{\tiny$\pm$0.032} & 0.583{\tiny$\pm$0.038} & 0.603{\tiny$\pm$0.012} & 0.585{\tiny$\pm$0.035} & 0.602{\tiny$\pm$0.031} \\
abalone & 0.573{\tiny$\pm$0.027} & 0.567{\tiny$\pm$0.030} & \textbf{0.578}{\tiny$\pm$0.025} & 0.567{\tiny$\pm$0.035} & 0.567{\tiny$\pm$0.031} \\
airfoil\_self\_noise & \textbf{0.936}{\tiny$\pm$0.018} & 0.929{\tiny$\pm$0.015} & 0.932{\tiny$\pm$0.011} & 0.934{\tiny$\pm$0.014} & 0.926{\tiny$\pm$0.004} \\
forest\_fires & 0.000{\tiny$\pm$0.000} & \textbf{0.003}{\tiny$\pm$0.008} & 0.000{\tiny$\pm$0.000} & 0.000{\tiny$\pm$0.000} & 0.000{\tiny$\pm$0.000} \\
health\_insurance & 0.378{\tiny$\pm$0.031} & \textbf{0.382}{\tiny$\pm$0.031} & 0.378{\tiny$\pm$0.025} & 0.377{\tiny$\pm$0.032} & 0.376{\tiny$\pm$0.032} \\
miami\_housing & \textbf{0.894}{\tiny$\pm$0.010} & 0.891{\tiny$\pm$0.010} & \textbf{0.894}{\tiny$\pm$0.008} & 0.889{\tiny$\pm$0.010} & 0.893{\tiny$\pm$0.010} \\
pumadyn32nh & \textbf{0.588}{\tiny$\pm$0.009} & 0.572{\tiny$\pm$0.021} & 0.579{\tiny$\pm$0.013} & 0.562{\tiny$\pm$0.021} & 0.575{\tiny$\pm$0.019} \\
sarcos & \textbf{0.971}{\tiny$\pm$0.003} & 0.970{\tiny$\pm$0.004} & 0.970{\tiny$\pm$0.003} & 0.970{\tiny$\pm$0.003} & 0.969{\tiny$\pm$0.005} \\
\midrule
\multicolumn{6}{l}{\emph{Multilabel (mean per-label balanced accuracy)}} \\
emotions & \textbf{0.753}{\tiny$\pm$0.014} & 0.736{\tiny$\pm$0.010} & 0.736{\tiny$\pm$0.025} & 0.741{\tiny$\pm$0.013} & 0.744{\tiny$\pm$0.010} \\
scene & 0.848{\tiny$\pm$0.010} & 0.851{\tiny$\pm$0.014} & 0.849{\tiny$\pm$0.011} & \textbf{0.852}{\tiny$\pm$0.013} & 0.851{\tiny$\pm$0.011} \\
yeast & 0.580{\tiny$\pm$0.017} & 0.589{\tiny$\pm$0.013} & 0.585{\tiny$\pm$0.004} & 0.586{\tiny$\pm$0.011} & \textbf{0.594}{\tiny$\pm$0.009} \\
\midrule
Average rank & 2.24 & 3.26 & 2.72 & 3.15 & 3.63 \\
Wins & 12 & 4 & 5 & 4 & 1 \\
\bottomrule
\end{tabular}
\end{table}

\paragraph{SVM.} SimOpt-HPO had the best average rank (2.54), followed by TPE (2.72), random search (2.96), SMAC3 (3.13) and BOHB (3.65). The Friedman test does not reject equal performance ($\chi^2_F=7.09$, $p=0.13$; Iman--Davenport $F=1.84$, $p=0.13$), and no pair is separated by the critical difference ($\mathrm{CD}=1.27$). Against TPE, SimOpt-HPO won and lost 11 times each (mean difference $+0.0001$, $p=0.76$). Its largest margin was over BOHB (15 wins, 6 losses, $p=0.12$, Holm-adjusted $p=0.49$). By task type, SimOpt-HPO ranked first on classification (2.38) and multilabel (1.67), while on regression TPE ranked first (2.50), followed by random search (3.00), and SimOpt-HPO tied with BOHB (3.13).

\paragraph{MLP.} SimOpt-HPO again had the best average rank (2.24), followed by TPE (2.72), SMAC3 (3.15), random search (3.26) and BOHB (3.63). It had the best score on 12 of 23 datasets. The Friedman test rejects equal performance ($\chi^2_F=10.79$, $p=0.029$; $F=2.92$, $p=0.025$). With $\mathrm{CD}=1.27$, SimOpt-HPO is significantly better than BOHB (difference 1.39); no other pair is separated. The Holm-corrected Wilcoxon test does not confirm this difference: SimOpt-HPO won on 16 datasets against BOHB and lost on 6 ($p=0.050$, adjusted $0.20$). Against SMAC3 it won 17 and lost 5 ($p=0.12$, adjusted $0.35$). Against TPE it won 13 and lost 9, with a slightly negative mean difference ($-0.0015$, median $+0.0006$, $p=0.45$). SimOpt-HPO ranked first on regression (1.81, against 2.06 for TPE) and classification (2.17), but fourth on the three multilabel datasets (3.67), where BOHB ranked first (2.00).

\paragraph{Pooled.} Over the 46 problems the Friedman test rejects equal performance ($\chi^2_F=17.05$, $p=0.002$; $F=4.60$, $p=0.002$). The average ranks are SimOpt-HPO 2.39, TPE 2.72, random search 3.11, SMAC3 3.14 and BOHB 3.64. With $\mathrm{CD}=0.90$, SimOpt-HPO and TPE are both significantly better than BOHB (differences 1.25 and 0.92); no other pair is separated. The Holm-corrected Wilcoxon tests, which compare SimOpt-HPO with each baseline, agree on BOHB, but only narrowly: SimOpt-HPO won 31 of 46 problems (12 losses, 3 ties, $p=0.012$, adjusted $p=0.0497$). It also won 31 against SMAC3 (13 losses, adjusted $p=0.23$) and 30 against random search (15 losses, adjusted $p=0.33$). Against TPE the record is 24 wins, 20 losses and 2 ties, with mean difference $-0.0007$, median $+0.0003$, and $p=0.78$.

The two summaries of the SimOpt-HPO--TPE comparison point the same way. SimOpt-HPO wins slightly more often, TPE wins by slightly larger margins when it wins (for example on airfoil\_self\_noise with the SVM, 0.855 against 0.821), and the mean scores over all 46 problems are 0.7159 for SimOpt-HPO and 0.7166 for TPE. The two methods are not distinguishable on this evidence.

\subsection{What the race changes}
\label{sec:diagnostics}

\paragraph{The returned configuration.} The race changed SimOpt-HPO's answer in most tuning runs. In 57\% of SVM runs and 73\% of MLP runs, the configuration with the highest pooled mean after the race was not the configuration with the highest single score in the search phase. The configuration that the search phase would have returned had, on average, a first score 0.0023 (SVM) and 0.0052 (MLP) higher than the pooled mean of the configuration finally returned. That is the size of the optimism the race removed from the reported score.

\paragraph{Optimism of the reported score.} On the MLP problems the optimism gap was $-0.0001$ for SimOpt-HPO, against $+0.0047$ (TPE), $+0.0062$ (random search), $+0.0073$ (SMAC3) and $+0.0091$ (BOHB) for the baselines, which report a single best evaluation. On average, SimOpt-HPO's reported score thus matched its test score. On the SVM problems all gaps were negative ($-0.008$ to $-0.003$): for every method, the gain from refitting on the full outer training data, which is 50\% larger than an inner training set, outweighed selection bias. The SVM gaps therefore do not separate the methods.

\begin{figure}[t]
\centering
\includegraphics[width=\linewidth]{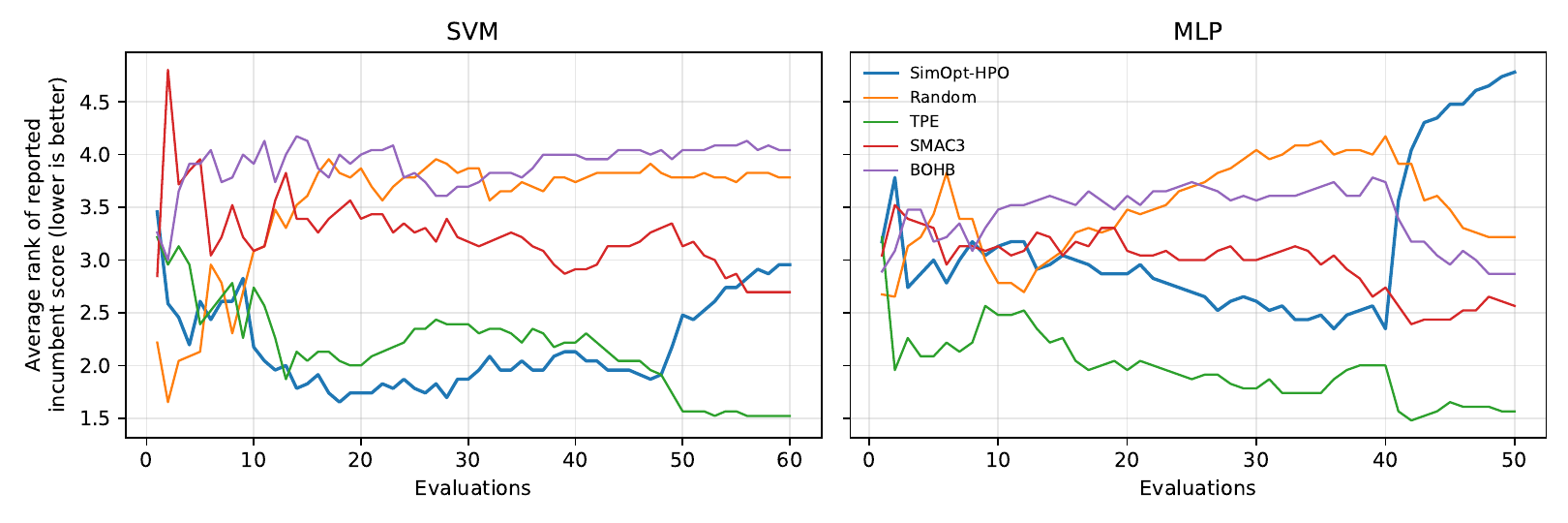}
\caption{Average rank over the 23 datasets of each method's reported incumbent inner score after each evaluation (lower is better), for the five methods. Scores are averaged over outer splits before ranking. SimOpt-HPO's rank falls when the race begins, because its reported score becomes a pooled mean over several replications.}
\label{fig:anytime}
\end{figure}

\begin{figure}[t]
\centering
\includegraphics[width=\linewidth]{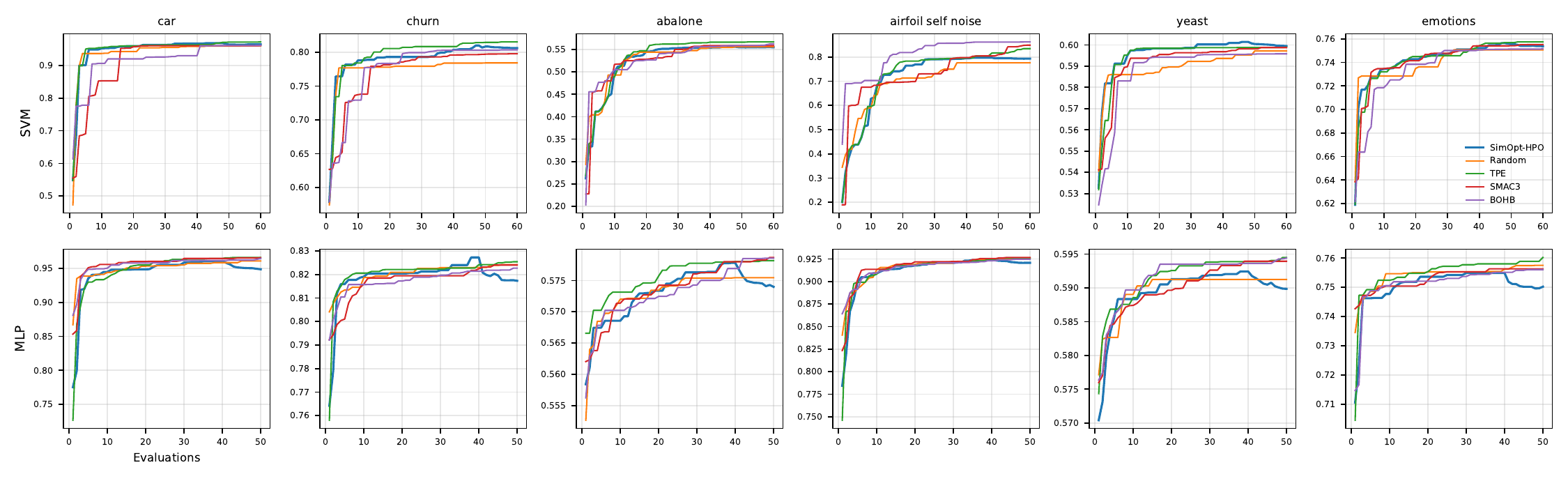}
\caption{Reported incumbent inner score versus evaluations on six datasets, averaged over the five outer splits. Top: SVM. Bottom: MLP. SimOpt-HPO's curves can decrease, because race replications are pooled into the incumbent's estimate.}
\label{fig:convergence}
\end{figure}

\paragraph{Search quality and anytime ranks.} By the best single inner evaluation observed, SimOpt-HPO ranked first (1.96 over the 46 problems), narrowly ahead of TPE (2.02), then SMAC3 (3.13), BOHB (3.89) and random search (4.00). Its search phase therefore finds configurations at least as good as TPE's, despite having 20\% fewer proposals. Figure~\ref{fig:anytime} shows the average rank of each method's \emph{reported} incumbent score over the budget. During the search phase SimOpt-HPO ranks close to TPE, ahead of it on SVM and behind it on MLP, and then falls sharply when the race begins, after evaluation 48 (SVM) or 40 (MLP). This is expected, because the race replaces the best of many single scores by a pooled mean, which is less biased and so lower. By the end, TPE ranks first on reported score for both families (1.52 for SVM, 1.57 for MLP), while SimOpt-HPO ranks third (SVM) and last (MLP). On the outer test, SimOpt-HPO ranks first. The reported inner score is therefore a poor criterion for comparing HPO methods that treat noise differently, and the comparison in this paper is based on the outer-test scores. Figure~\ref{fig:convergence} shows the same effect on six datasets.

%==========================================================================
\section{Discussion}
\label{sec:discussion}

SimOpt-HPO's search phase is TPE with a small share of uniform draws. By the best single evaluation observed, it searched as well as TPE despite having 20\% fewer proposals, and its final models were on a par with TPE's. Most of the final model quality therefore comes from the proposal mechanism, since the race can only choose among configurations that the search has already found.

The race changed the returned configuration in most runs, but its effect on final model quality, compared with TPE alone, is within noise. The race spends 20\% of the budget without exploring, which costs some search progress at these short budgets, but the choice among the finalists then rests on four to five evaluations each instead of one. On these problems the cost and the benefit roughly cancel in the mean, with SimOpt-HPO placing slightly better than TPE more often. The ranking by task type suggests where replication helps and where more search would. SimOpt-HPO did best on MLP regression and SVM classification and multilabel tasks, where noise is substantial relative to the differences between good configurations. TPE did best on SVM regression, where a few configurations are much better than the rest and further search pays off more than replication.

The clearer gain is in the reported score. In practice the tuned score is often reported, or used to choose between model families, without an outer loop, and a method that does not overstate it is then preferable even at equal test performance. On the MLP problems the baselines over-reported by 0.005--0.009 on average, whereas SimOpt-HPO's mean reported score was within 0.0001 of its mean test score. The SVM problems do not show this gain, because there the reported scores of all methods were below their test scores.

The consistency result does not explain these findings. Proposition~\ref{prop:race} covers the implementation that was tested, but it is an asymptotic statement that would hold without the race, and the budgets here were only 50--60 evaluations. Remark~\ref{rem:race} discusses what the race does at such budgets.

The results suggest several changes to the race. Its length could be adaptive, with the search ending when TPE's improvements level off instead of at a fixed 80\%; problems like SVM regression would then get more search. A statistical test, as in F-race \citep{birattari2002frace}, could drop clearly inferior finalists and leave the saved replications for the close contenders or for more search. Replications could also be allocated by the probability of correct selection, as in OCBA \citep{chen2000ocba}, instead of round-robin. Finally, evaluating all finalists on the same partitions, that is, with common random numbers, would pair their comparisons.

\paragraph{Limitations.} The benchmark covers 23 small to medium tabular datasets, seven of them subsampled to 5{,}000 instances, and two model families with three- to six-dimensional search spaces. Budgets were 50--60 evaluations, and every method ran with its default settings. Each model family was run once, with one set of outer splits. In five independent replicates of a development-stage variant (SVM, the 12 classification datasets), seeds and outer splits alone moved the 12-dataset mean score by 0.006, which is of the same order as the differences between methods here. The three multilabel datasets were taken as the standard benchmarks and not by the selection rule. SimOpt-HPO was chosen after other designs had been examined on the development suite and run alongside it in the held-out jobs. Its parameters were not tuned on the held-out suite, but the method itself is the outcome of that development process, and the set of methods compared here was fixed after the held-out results were known. The one Holm-significant result, against BOHB on the pooled problems (adjusted $p=0.0497$), depends on the number of comparisons and should be read as borderline. The SVM solver cap of $10^6$ iterations may have penalized polynomial-kernel configurations, although it applied equally to all methods. BOHB had only two fidelity levels, and DEHB could not be included. With $N=23$ datasets per family the tests have limited power, and a non-significant difference, in particular between SimOpt-HPO and TPE, should not be read as evidence of equivalence.

%==========================================================================
\section{Conclusions}
\label{sec:conclusion}

SimOpt-HPO treats hyperparameter tuning as a simulation-optimization problem: it searches with TPE and then races the three best configurations on fresh data splits. On a held-out suite of 23 OpenML datasets, covering classification, regression and multilabel classification, it had the best average rank among five methods for both SVMs and MLPs. On the pooled problems it was significantly better than BOHB, narrowly so by the Holm-corrected Wilcoxon test, and it was not distinguishable from TPE. The race changed the returned configuration in most runs. On the MLP problems it also removed the average optimism of the reported score, which all four baselines showed; on the SVM problems no method over-reported on average, so the race had no such advantage there.

A TPE search can therefore end with a short replication race among the top three configurations at little cost: in this study the returned models were on a par with TPE's, and the reported scores were less optimistic where optimism was a problem. Adaptive race lengths, statistical elimination and selection-based allocation of replications remain to be tested, and the released harness allows this under the same protocol.

\section*{Code and data availability}
{\sloppy The \texttt{simopt-hpo} package, including SimOpt-HPO (\texttt{run\_simopt\_hpo}), all baselines and the benchmark harness, is open source under the MIT license at \url{https://github.com/MeMashayekhi/simopt-hpo} and archived at Zenodo \citep{mashayekhi2026simopthpo}. The held-out study is reproduced by \texttt{benchmarks/run\_suite\_benchmark.py}, and every figure, table and statistic in this paper by \texttt{benchmarks/make\_manuscript\_assets.py}. The study was run with version 0.1.0 of the package, in which SimOpt-HPO was named \texttt{ashet\_race} and the development-stage variants were included; version 0.2.0 removes those variants and gives identical results for SimOpt-HPO with the same seeds. The development suite, with those variants, is reproduced by \texttt{benchmarks/run\_task\_benchmark.py} in version 0.1.0. All datasets are public and are downloaded from OpenML by the identifiers in Table~\ref{tab:datasets}, or are included in scikit-learn.\par}

%==========================================================================


\begin{thebibliography}{99}
\providecommand{\natexlab}[1]{#1}

\bibitem[Akiba et~al.(2019)]{akiba2019optuna}
T.~Akiba, S.~Sano, T.~Yanase, T.~Ohta, and M.~Koyama.
\newblock Optuna: A next-generation hyperparameter optimization framework.
\newblock In \emph{Proceedings of the 25th ACM SIGKDD International Conference on Knowledge Discovery \& Data Mining}, pages 2623--2631, 2019.

\bibitem[Amaran et~al.(2016)]{amaran2016simulation}
S.~Amaran, N.~V. Sahinidis, B.~Sharda, and S.~J. Bury.
\newblock Simulation optimization: A review of algorithms and applications.
\newblock \emph{Annals of Operations Research}, 240:351--380, 2016.

\bibitem[Andrad{\'o}ttir(2006)]{andradottir2006overview}
S.~Andrad{\'o}ttir.
\newblock An overview of simulation optimization via random search.
\newblock In S.~G. Henderson and B.~L. Nelson, editors, \emph{Handbooks in Operations Research and Management Science, Vol.~13: Simulation}, pages 617--631. Elsevier, 2006.

\bibitem[Andrad{\'o}ttir and Prudius(2009)]{andradottir2009beese}
S.~Andrad{\'o}ttir and A.~A. Prudius.
\newblock Balanced explorative and exploitative search with estimation for simulation optimization.
\newblock \emph{INFORMS Journal on Computing}, 21(2):193--208, 2009.

\bibitem[Awad et~al.(2021)]{awad2021dehb}
N.~Awad, N.~Mallik, and F.~Hutter.
\newblock {DEHB}: Evolutionary hyperband for scalable, robust and efficient hyperparameter optimization.
\newblock In \emph{Proceedings of the 30th International Joint Conference on Artificial Intelligence}, pages 2147--2153, 2021.

\bibitem[Benavoli et~al.(2016)]{benavoli2016posthoc}
A.~Benavoli, G.~Corani, and F.~Mangili.
\newblock Should we really use post-hoc tests based on mean-ranks?
\newblock \emph{Journal of Machine Learning Research}, 17(5):1--10, 2016.

\bibitem[Bergstra et~al.(2011)]{bergstra2011algorithms}
J.~Bergstra, R.~Bardenet, Y.~Bengio, and B.~K{\'e}gl.
\newblock Algorithms for hyper-parameter optimization.
\newblock In \emph{Advances in Neural Information Processing Systems 24}, 2011.

\bibitem[Bergstra and Bengio(2012)]{bergstra2012random}
J.~Bergstra and Y.~Bengio.
\newblock Random search for hyper-parameter optimization.
\newblock \emph{Journal of Machine Learning Research}, 13:281--305, 2012.

\bibitem[Bergstra et~al.(2013)]{bergstra2013hyperopt}
J.~Bergstra, D.~Yamins, and D.~Cox.
\newblock Making a science of model search: Hyperparameter optimization in hundreds of dimensions for vision architectures.
\newblock In \emph{Proceedings of the 30th International Conference on Machine Learning}, PMLR 28, 2013.

\bibitem[Birattari et~al.(2002)]{birattari2002frace}
M.~Birattari, T.~St{\"u}tzle, L.~Paquete, and K.~Varrentrapp.
\newblock A racing algorithm for configuring metaheuristics.
\newblock In \emph{Proceedings of the Genetic and Evolutionary Computation Conference (GECCO)}, pages 11--18, 2002.

\bibitem[Bischl et~al.(2021)]{bischl2021cc18}
B.~Bischl, G.~Casalicchio, M.~Feurer, P.~Gijsbers, F.~Hutter, M.~Lang, R.~G. Mantovani, J.~N. van~Rijn, and J.~Vanschoren.
\newblock {OpenML} benchmarking suites.
\newblock In \emph{Proceedings of the Neural Information Processing Systems Track on Datasets and Benchmarks}, 2021.

\bibitem[Bischl et~al.(2023)]{bischl2023hpo}
B.~Bischl, M.~Binder, M.~Lang, T.~Pielok, J.~Richter, S.~Coors, J.~Thomas, T.~Ullmann, M.~Becker, A.-L. Boulesteix, D.~Deng, and M.~Lindauer.
\newblock Hyperparameter optimization: Foundations, algorithms, best practices, and open challenges.
\newblock \emph{WIREs Data Mining and Knowledge Discovery}, 13(2):e1484, 2023.

\bibitem[Boutell et~al.(2004)]{boutell2004scene}
M.~R. Boutell, J.~Luo, X.~Shen, and C.~M. Brown.
\newblock Learning multi-label scene classification.
\newblock \emph{Pattern Recognition}, 37(9):1757--1771, 2004.

\bibitem[Bouthillier et~al.(2021)]{bouthillier2021variance}
X.~Bouthillier, P.~Delaunay, M.~Bronzi, A.~Trofimov, B.~Nichyporuk, J.~Szeto, N.~Mohammadi~Sepahvand, E.~Raff, K.~Madan, V.~Voleti, S.~Ebrahimi~Kahou, V.~Michalski, T.~Arbel, C.~Pal, G.~Varoquaux, and P.~Vincent.
\newblock Accounting for variance in machine learning benchmarks.
\newblock In \emph{Proceedings of Machine Learning and Systems 3}, 2021.

\bibitem[Cawley and Talbot(2010)]{cawley2010overfitting}
G.~C. Cawley and N.~L.~C. Talbot.
\newblock On over-fitting in model selection and subsequent selection bias in performance evaluation.
\newblock \emph{Journal of Machine Learning Research}, 11:2079--2107, 2010.

\bibitem[Chang and Lin(2011)]{chang2011libsvm}
C.-C. Chang and C.-J. Lin.
\newblock {LIBSVM}: A library for support vector machines.
\newblock \emph{ACM Transactions on Intelligent Systems and Technology}, 2(3):27:1--27:27, 2011.

\bibitem[Chen et~al.(2000)]{chen2000ocba}
C.-H. Chen, J.~Lin, E.~Y{\"u}cesan, and S.~E. Chick.
\newblock Simulation budget allocation for further enhancing the efficiency of ordinal optimization.
\newblock \emph{Discrete Event Dynamic Systems}, 10(3):251--270, 2000.

\bibitem[Cortes and Vapnik(1995)]{cortes1995support}
C.~Cortes and V.~Vapnik.
\newblock Support-vector networks.
\newblock \emph{Machine Learning}, 20(3):273--297, 1995.

\bibitem[Cowen-Rivers et~al.(2022)]{cowenrivers2022hebo}
A.~I. Cowen-Rivers, W.~Lyu, R.~Tutunov, Z.~Wang, A.~Grosnit, R.~R. Griffiths, A.~M. Maraval, H.~Jianye, J.~Wang, J.~Peters, and H.~Bou-Ammar.
\newblock {HEBO}: Pushing the limits of sample-efficient hyper-parameter optimisation.
\newblock \emph{Journal of Artificial Intelligence Research}, 74:1269--1349, 2022.

\bibitem[Dem{\v s}ar(2006)]{demsar2006statistical}
J.~Dem{\v s}ar.
\newblock Statistical comparisons of classifiers over multiple data sets.
\newblock \emph{Journal of Machine Learning Research}, 7:1--30, 2006.

\bibitem[Eggensperger et~al.(2021)]{eggensperger2021hpobench}
K.~Eggensperger, P.~M{\"u}ller, N.~Mallik, M.~Feurer, R.~Sass, A.~Klein, N.~Awad, M.~Lindauer, and F.~Hutter.
\newblock {HPOBench}: A collection of reproducible multi-fidelity benchmark problems for {HPO}.
\newblock In \emph{NeurIPS Datasets and Benchmarks Track}, 2021.

\bibitem[Elisseeff and Weston(2001)]{elisseeff2001yeast}
A.~Elisseeff and J.~Weston.
\newblock A kernel method for multi-labelled classification.
\newblock In \emph{Advances in Neural Information Processing Systems 14}, pages 681--687, 2001.

\bibitem[Eriksson et~al.(2019)]{eriksson2019turbo}
D.~Eriksson, M.~Pearce, J.~Gardner, R.~D. Turner, and M.~Poloczek.
\newblock Scalable global optimization via local {Bayesian} optimization.
\newblock In \emph{Advances in Neural Information Processing Systems 32}, 2019.

\bibitem[Falkner et~al.(2018)]{falkner2018bohb}
S.~Falkner, A.~Klein, and F.~Hutter.
\newblock {BOHB}: Robust and efficient hyperparameter optimization at scale.
\newblock In \emph{Proceedings of the 35th International Conference on Machine Learning}, PMLR 80, pages 1437--1446, 2018.

\bibitem[Feurer and Hutter(2019)]{feurer2019hpo}
M.~Feurer and F.~Hutter.
\newblock Hyperparameter optimization.
\newblock In F.~Hutter, L.~Kotthoff, and J.~Vanschoren, editors, \emph{Automated Machine Learning: Methods, Systems, Challenges}, pages 3--33. Springer, 2019.

\bibitem[Feurer et~al.(2021)]{feurer2021openmlpython}
M.~Feurer, J.~N. van Rijn, A.~Kadra, P.~Gijsbers, N.~Mallik, S.~Ravi, A.~M{\"u}ller, J.~Vanschoren, and F.~Hutter.
\newblock {OpenML-Python}: An extensible {Python} {API} for {OpenML}.
\newblock \emph{Journal of Machine Learning Research}, 22(100):1--5, 2021.

\bibitem[Fischer et~al.(2023)]{fischer2023ctr23}
S.~F. Fischer, L.~Harutyunyan, M.~Feurer, and B.~Bischl.
\newblock {OpenML-CTR23}: A curated tabular regression benchmarking suite.
\newblock In \emph{AutoML Conference 2023 (Workshop Track)}, 2023.

\bibitem[Frazier(2018)]{frazier2018tutorial}
P.~I. Frazier.
\newblock A tutorial on {Bayesian} optimization.
\newblock arXiv:1807.02811, 2018.

\bibitem[Friedman(1937)]{friedman1937use}
M.~Friedman.
\newblock The use of ranks to avoid the assumption of normality implicit in the analysis of variance.
\newblock \emph{Journal of the American Statistical Association}, 32(200):675--701, 1937.

\bibitem[Fu(2002)]{fu2002optimization}
M.~C. Fu.
\newblock Optimization for simulation: Theory vs. practice.
\newblock \emph{INFORMS Journal on Computing}, 14(3):192--215, 2002.

\bibitem[Garnett(2023)]{garnett2023bayesian}
R.~Garnett.
\newblock \emph{Bayesian Optimization}.
\newblock Cambridge University Press, 2023.

\bibitem[Glasserman and Yao(1992)]{glasserman1992crn}
P.~Glasserman and D.~D. Yao.
\newblock Some guidelines and guarantees for common random numbers.
\newblock \emph{Management Science}, 38(6):884--908, 1992.

\bibitem[Holm(1979)]{holm1979simple}
S.~Holm.
\newblock A simple sequentially rejective multiple test procedure.
\newblock \emph{Scandinavian Journal of Statistics}, 6(2):65--70, 1979.

\bibitem[Hong and Nelson(2006)]{hong2006compass}
L.~J. Hong and B.~L. Nelson.
\newblock Discrete optimization via simulation using {COMPASS}.
\newblock \emph{Operations Research}, 54(1):115--129, 2006.

\bibitem[Hutter et~al.(2011)]{hutter2011smac}
F.~Hutter, H.~H. Hoos, and K.~Leyton-Brown.
\newblock Sequential model-based optimization for general algorithm configuration.
\newblock In \emph{Learning and Intelligent Optimization (LION 5)}, LNCS 6683, pages 507--523. Springer, 2011.

\bibitem[Hvarfner et~al.(2022)]{hvarfner2022pibo}
C.~Hvarfner, D.~Stoll, A.~Souza, M.~Lindauer, F.~Hutter, and L.~Nardi.
\newblock $\pi${BO}: Augmenting acquisition functions with user beliefs for {Bayesian} optimization.
\newblock In \emph{International Conference on Learning Representations}, 2022.

\bibitem[Iman and Davenport(1980)]{iman1980approximations}
R.~L. Iman and J.~M. Davenport.
\newblock Approximations of the critical region of the {Friedman} statistic.
\newblock \emph{Communications in Statistics -- Theory and Methods}, 9(6):571--595, 1980.

\bibitem[Jamieson and Talwalkar(2016)]{jamieson2016successive}
K.~Jamieson and A.~Talwalkar.
\newblock Non-stochastic best arm identification and hyperparameter optimization.
\newblock In \emph{Proceedings of the 19th International Conference on Artificial Intelligence and Statistics}, PMLR 51, pages 240--248, 2016.

\bibitem[Karl et~al.(2023)]{karl2023mohpo}
F.~Karl, T.~Pielok, J.~Moosbauer, F.~Pfisterer, S.~Coors, M.~Binder, L.~Schneider, J.~Thomas, J.~Richter, M.~Lang, E.~C. Garrido-Merch{\'a}n, J.~Branke, and B.~Bischl.
\newblock Multi-objective hyperparameter optimization in machine learning---An overview.
\newblock \emph{ACM Transactions on Evolutionary Learning and Optimization}, 3(4):1--50, 2023.

\bibitem[Kim and Nelson(2006)]{kim2006selecting}
S.-H. Kim and B.~L. Nelson.
\newblock Selecting the best system.
\newblock In S.~G. Henderson and B.~L. Nelson, editors, \emph{Handbooks in Operations Research and Management Science, Vol.~13: Simulation}, pages 501--534. Elsevier, 2006.

\bibitem[Kingma and Ba(2015)]{kingma2015adam}
D.~P. Kingma and J.~Ba.
\newblock Adam: A method for stochastic optimization.
\newblock In \emph{International Conference on Learning Representations}, 2015.

\bibitem[Law(2015)]{law2015simulation}
A.~M. Law.
\newblock \emph{Simulation Modeling and Analysis}.
\newblock McGraw-Hill, New York, 5th edition, 2015.

\bibitem[Li et~al.(2018)]{li2018hyperband}
L.~Li, K.~Jamieson, G.~DeSalvo, A.~Rostamizadeh, and A.~Talwalkar.
\newblock Hyperband: A novel bandit-based approach to hyperparameter optimization.
\newblock \emph{Journal of Machine Learning Research}, 18(185):1--52, 2018.

\bibitem[Lindauer et~al.(2022)]{lindauer2022smac3}
M.~Lindauer, K.~Eggensperger, M.~Feurer, A.~Biedenkapp, D.~Deng, C.~Benjamins, T.~Ruhkopf, R.~Sass, and F.~Hutter.
\newblock {SMAC3}: A versatile {Bayesian} optimization package for hyperparameter optimization.
\newblock \emph{Journal of Machine Learning Research}, 23(54):1--9, 2022.

\bibitem[Liu et~al.(2024)]{liu2024llambo}
T.~Liu, N.~Astorga, N.~Seedat, and M.~van~der Schaar.
\newblock Large language models to enhance {Bayesian} optimization.
\newblock In \emph{International Conference on Learning Representations}, 2024.

\bibitem[L{\'o}pez-Ib{\'a}{\~n}ez et~al.(2016)]{lopezibanez2016irace}
M.~L{\'o}pez-Ib{\'a}{\~n}ez, J.~Dubois-Lacoste, L.~P{\'e}rez~C{\'a}ceres, M.~Birattari, and T.~St{\"u}tzle.
\newblock The irace package: Iterated racing for automatic algorithm configuration.
\newblock \emph{Operations Research Perspectives}, 3:43--58, 2016.

\bibitem[Mallik et~al.(2023)]{mallik2023priorband}
N.~Mallik, E.~Bergman, C.~Hvarfner, D.~Stoll, M.~Janowski, M.~Lindauer, L.~Nardi, and F.~Hutter.
\newblock {PriorBand}: Practical hyperparameter optimization in the age of deep learning.
\newblock In \emph{Advances in Neural Information Processing Systems 36}, 2023.

\bibitem[Maron and Moore(1994)]{maron1994hoeffding}
O.~Maron and A.~W. Moore.
\newblock Hoeffding races: Accelerating model selection search for classification and function approximation.
\newblock In \emph{Advances in Neural Information Processing Systems 6}, pages 59--66, 1994.

\bibitem[Mashayekhi(2022)]{mashayekhi2022dissertation}
M.~Mashayekhi.
\newblock \emph{Convergent and Efficient Methods to Optimize Deep Learning}.
\newblock PhD dissertation, The Ohio State University, Columbus, OH, 2022.

\bibitem[Mashayekhi(2026)]{mashayekhi2026simopthpo}
M.~Mashayekhi.
\newblock simopt-hpo: simulation-optimization hyperparameter search for noisy objectives (software).
\newblock Zenodo, 2026.
\newblock \doi{10.5281/zenodo.24908333}.

\bibitem[Mashayekhi and Allen(2022)]{mashayekhi2022ssrn}
M.~Mashayekhi and T.~T. Allen.
\newblock Hyperparameter optimization for deep learning neural networks using simulation optimization.
\newblock SSRN preprint, 2022.

\bibitem[Mashayekhi and Allen(2025)]{mashayekhi2025arch}
M.~Mashayekhi and T.~T. Allen.
\newblock Automated, rapid, and convergent hyperparameter optimizer ({ARCH}) for neural network classifiers.
\newblock \emph{Quality Engineering}, 37(2):231--246, 2025.
\newblock \doi{10.1080/08982112.2024.2374888}.

\bibitem[M{\"u}ller et~al.(2023)]{muller2023pfns4bo}
S.~M{\"u}ller, M.~Feurer, N.~Hollmann, and F.~Hutter.
\newblock {PFNs4BO}: In-context learning for {Bayesian} optimization.
\newblock In \emph{Proceedings of the 40th International Conference on Machine Learning}, PMLR 202, 2023.

\bibitem[Nemenyi(1963)]{nemenyi1963distribution}
P.~B. Nemenyi.
\newblock \emph{Distribution-free Multiple Comparisons}.
\newblock PhD thesis, Princeton University, 1963.

\bibitem[Pedregosa et~al.(2011)]{pedregosa2011scikit}
F.~Pedregosa, G.~Varoquaux, A.~Gramfort, V.~Michel, B.~Thirion, O.~Grisel, M.~Blondel, P.~Prettenhofer, R.~Weiss, V.~Dubourg, J.~Vanderplas, A.~Passos, D.~Cournapeau, M.~Brucher, M.~Perrot, and {\'E}.~Duchesnay.
\newblock Scikit-learn: Machine learning in {Python}.
\newblock \emph{Journal of Machine Learning Research}, 12:2825--2830, 2011.

\bibitem[Pfisterer et~al.(2022)]{pfisterer2022yahpo}
F.~Pfisterer, L.~Schneider, J.~Moosbauer, M.~Binder, and B.~Bischl.
\newblock {YAHPO} {Gym}: An efficient multi-objective multi-fidelity benchmark for hyperparameter optimization.
\newblock In \emph{International Conference on Automated Machine Learning}, PMLR 188, 2022.

\bibitem[Rakotoarison et~al.(2024)]{rakotoarison2024ifbo}
H.~Rakotoarison, S.~Adriaensen, N.~Mallik, S.~Garibov, E.~Bergman, and F.~Hutter.
\newblock In-context freeze-thaw {Bayesian} optimization for hyperparameter optimization.
\newblock In \emph{Proceedings of the 41st International Conference on Machine Learning}, PMLR 235, 2024.

\bibitem[Ramamohan et~al.(2024)]{ramamohan2024discrete}
V.~Ramamohan, S.~Singhal, A.~R. Gupta, and N.~B. Bolia.
\newblock Discrete simulation optimization for tuning machine learning method hyperparameters.
\newblock \emph{Journal of Simulation}, 18(5):745--765, 2024.
\newblock \doi{10.1080/17477778.2023.2219401}.

\bibitem[Snoek et~al.(2012)]{snoek2012practical}
J.~Snoek, H.~Larochelle, and R.~P. Adams.
\newblock Practical {Bayesian} optimization of machine learning algorithms.
\newblock In \emph{Advances in Neural Information Processing Systems 25}, 2012.

\bibitem[Trohidis et~al.(2008)]{trohidis2008emotions}
K.~Trohidis, G.~Tsoumakas, G.~Kalliris, and I.~Vlahavas.
\newblock Multi-label classification of music into emotions.
\newblock In \emph{Proceedings of the 9th International Conference on Music Information Retrieval (ISMIR)}, pages 325--330, 2008.

\bibitem[Turner et~al.(2021)]{turner2021bbo}
R.~Turner, D.~Eriksson, M.~McCourt, J.~Kiili, E.~Laaksonen, Z.~Xu, and I.~Guyon.
\newblock {Bayesian} optimization is superior to random search for machine learning hyperparameter tuning: Analysis of the black-box optimization challenge 2020.
\newblock In \emph{Proceedings of the NeurIPS 2020 Competition and Demonstration Track}, PMLR 133, pages 3--26, 2021.

\bibitem[Vanschoren et~al.(2014)]{vanschoren2014openml}
J.~Vanschoren, J.~N. van Rijn, B.~Bischl, and L.~Torgo.
\newblock {OpenML}: Networked science in machine learning.
\newblock \emph{SIGKDD Explorations}, 15(2):49--60, 2014.

\bibitem[Varma and Simon(2006)]{varma2006bias}
S.~Varma and R.~Simon.
\newblock Bias in error estimation when using cross-validation for model selection.
\newblock \emph{BMC Bioinformatics}, 7:91, 2006.

\bibitem[Watanabe(2023)]{watanabe2023tpe}
S.~Watanabe.
\newblock Tree-structured {Parzen} estimator: Understanding its algorithm components and their roles for better empirical performance.
\newblock arXiv:2304.11127, 2023.

\bibitem[Wilcoxon(1945)]{wilcoxon1945individual}
F.~Wilcoxon.
\newblock Individual comparisons by ranking methods.
\newblock \emph{Biometrics Bulletin}, 1(6):80--83, 1945.

\bibitem[Yang and Shami(2020)]{yang2020hpo}
L.~Yang and A.~Shami.
\newblock On hyperparameter optimization of machine learning algorithms: Theory and practice.
\newblock \emph{Neurocomputing}, 415:295--316, 2020.

\bibitem[Zhang et~al.(2023)]{zhang2023llmhpo}
M.~R. Zhang, N.~Desai, J.~Bae, J.~Lorraine, and J.~Ba.
\newblock Using large language models for hyperparameter optimization.
\newblock arXiv:2312.04528, 2023.

\end{thebibliography}
\end{document}